\documentclass{article}
\usepackage{ijcai27}

\usepackage{times}
\usepackage{soul}
\usepackage{url}
\usepackage[hidelinks]{hyperref}
\usepackage[utf8]{inputenc}
\usepackage[small]{caption}
\usepackage{graphicx}
\usepackage{amsmath}
\usepackage{amsthm}
\usepackage{amssymb}
\usepackage{booktabs}
\usepackage{algorithm}
\usepackage{algorithmic}
\usepackage[switch]{lineno}
\usepackage{booktabs,multirow,graphicx,xcolor}

\title{DeFT: Learning Dynamic Deviations with Template Guidance for Traffic Forecasting}

\author{
Qi Feng$^1$
\and
Zidong Wang$^2$\and
Yujie Cui$^1$\and
Yibo Wu$^1$\and
Xiaoguang Gao$^1$\and\\
Bo Li$^{\ast}$$^1$\And
Yangyang Wang$^3$\\
\affiliations
$^1$Northwestern Polytechnical University, Xi'an, China\\
$^2$Taiyuan University of Technology, Taiyuan, China\\
$^3$Yan’an University, Yan'an, China\\
\emails
fq19990906@mail.nwpu.edu.cn,
wangzidong@tyut.edu.cn,
\{cyj0118,wuyibo\}@mail.nwpu.edu.cn,
\{cxg2012,libo803\}@nwpu.edu.cn,
wangyang2154@yau.edu.cn
}

\begin{document}

\maketitle

\begin{abstract}
Traffic forecasting is a core task in intelligent transportation systems. From a temporal perspective, traffic flow exhibits stable periodic patterns and dynamic deviations.Existing decomposition-based approaches commonly model these two components separately. However, the evolution of traffic deviations is often closely related to the underlying periodic patterns. Consequently, these patterns can provide valuable guidance for forecasting future deviations. Motivated by this, we propose \textbf{De}viation \textbf{F}orecasting with \textbf{T}emplate Guidance (\texttt{DeFT}), which explicitly leverages fixed daily cycle templates to guide the prediction of dynamic deviations. Specifically, a deviation encoder jointly encodes historical deviations and the corresponding template segment to characterize the current traffic state. A template encoder incorporates this state at the forecast boundary and recurrently processes the future template to capture the evolution of deviations. A single layer spatial temporal Transformer further models dependencies across time steps and sensors. The predicted deviations are added to the corresponding template values to obtain the final forecasts. Extensive experiments on eight real-world traffic datasets demonstrate that \texttt{DeFT} achieves state-of-the-art performance.

\end{abstract}

\section{Introduction}

Traffic forecasting is a fundamental task in intelligent transportation systems\cite{zhang2011data}, supporting a wide range of applications, including traffic management, route planning, and congestion mitigation\cite{lv2014traffic,jiang2023pdformer}. Accurate traffic forecasting remains challenging due to the complex spatial temporal dependencies inherent in traffic data\cite{zheng2020gman}. In recent years, spatial temporal graph neural networks (STGNNs) have achieved considerable success by integrating graph convolution networks with sequence modeling\cite{guo2019attention,li2021spatial,jiang2023spatio}. Subsequent studies have further improved forecasting accuracy through adaptive graph learning and dynamic spatial dependency modeling\cite{wu2020connecting,shao2022decoupled}.

Beyond spatial temporal dependencies, traffic data exhibit pronounced periodic patterns driven by recurring human activities, such as daily commute. Meanwhile, variations in travel demand and external conditions introduce dynamic deviations from these recurring patterns. Recently, decomposition-based approaches have attracted increasing attention for their ability to capture distinct temporal characteristics\cite{wu2021autoformer,murad2025wpmixer}. For instance, STWave\cite{fang2023spatio} decomposes traffic signals into trend and event through discrete wavelet transforms and models them separately. HyperD\cite{shao2026hyperd} explicitly decouples traffic signals into periodic and residual components through specialized representation modules. Similarly, CycleNet\cite{lin2024cyclenet} learns recurring cycles and performs forecasting on the residual sequences.

\begin{figure}[!t]
    \centering
    \includegraphics[width=\linewidth]{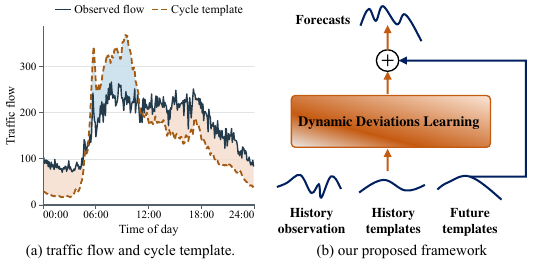}
    \caption{Motivation and overview of framework. (a) On PEMS04, observed flow rises more slowly than the cycle template during the morning, so the deviation changes from positive to negative. (b) Our framework uses the template to guide the prediction of deviations from recent observations, then adds the predicted deviations to the template to obtain the traffic forecast.}
    \label{fig:intro}
\end{figure}

Despite their effectiveness, existing approaches have paid limited attention to the relationship between periodic patterns and dynamic deviations. As illustrated in Figure \ref{fig:intro}(a), the observed traffic flow increases more slowly than the cycle template during the morning rush, resulting in a widening negative deviation. As the template subsequently declines, the observed flow remains relatively stable, and the deviation gradually turns positive. This observation suggests that the evolution of traffic deviations is closely associated with the underlying periodic trajectory.
To further investigate this relationship, we consider a simplified scenario involving two common variations in traffic patterns, namely amplitude variations and temporal shifts. In addition to irregular disturbances, observed traffic flow may deviate from its typical periodic pattern in both magnitude and timing. For amplitude variations, a fixed proportional increase in traffic demand results in larger deviations during peak hours than during off-peak hours. For temporal shifts, the same small delay produces larger deviations when the underlying periodic pattern changes more rapidly. Moreover, a delayed traffic peak can result in negative deviations during the rising phase and positive deviations during the falling phase. Consequently, even when amplitude scaling and temporal shifts remain constant, the magnitude and direction of deviations can vary substantially with the evolution of the underlying periodic pattern.

The above analysis provides two key insights for traffic forecasting:

\noindent\textbf{(1) Deviation Forecasting.} The recurring periodic pattern provides a stable reference that can be estimated in advance from historical observations. When traffic conditions follow their typical periodic patterns, both amplitude variations and temporal shifts are small. Incorporating the established periodic pattern into the prediction allows the model to concentrate on learning dynamic deviations, potentially reducing the complexity of the forecasting task.

\noindent\textbf{(2) Template Guidance.} The evolution of traffic deviations depends on both the magnitude and local slope of the cycle template under the assumed variations. Even when amplitude scaling and temporal shifts remain stable, deviations can vary substantially along the periodic trajectory. For instance, a delayed traffic peak can produce negative deviations during the rising phase and positive deviations during the falling phase. Therefore, the future periodic trajectory provides informative guidance for deviation forecasting.

Motivated by these two insights, we propose \texttt{DeFT} (\textbf{Deviation Forecasting with Template Guidance}), a novel framework that leverages prior periodic structures to guide dynamic deviation forecasting. As illustrated in Figure \ref{fig:intro}(b), \texttt{DeFT} constructs fixed cycle templates from the training data and formulates traffic forecasting as a conditional deviation forecasting problem. Specifically, a Deviation Encoder jointly encodes historical deviations and their corresponding templates to characterize the current traffic state. This state is subsequently incorporated into a Template Encoder, which progressively processes the future template to capture the evolution of deviations. Temporal and spatial Transformers further capture dependencies across time steps and sensors. Finally, the predicted deviations are added to the corresponding cycle templates to obtain traffic forecasts. Our main contributions are as follows:
\begin{itemize}
    \item 
    Motivated by our analysis of amplitude variations and temporal shifts in traffic patterns, we propose \texttt{DeFT}, a novel traffic forecasting framework that leverages prior periodic structures to guide the prediction of dynamic deviations.
    \item 
    We design a Deviation Encoder to characterize the current traffic state and incorporate this state into the Template Encoder at the forecast boundary. This design enables the modeling of future deviations conditioned on both historical traffic dynamics and future periodic trajectories.
    \item 
    Extensive experiments on eight real-world traffic datasets demonstrate that \texttt{DeFT} achieves state-of-the-art performance in both traffic flow and speed forecasting. Further ablation studies and case studies substantiate the effectiveness of our proposed framework.
\end{itemize}
\section{Related Work}
\subsection{Spatial Temporal Modeling}
To capture the complex spatial temporal dependency in traffic flow, previous studies have primarily focused on designing spatial learning modules and integrating them with sequence models. Given the inherent graph structure of traffic networks, STGNNs have become a dominant approach to traffic forecasting. For example, STGCN\cite{yu2017spatio} combines graph convolutions with temporal convolutions, while DCRNN\cite{li2017diffusion} replaces the fully connected operations in GRUs with bidirectional diffusion convolutions. Since predefined graphs may inadequately capture latent spatial dependencies among nodes\cite{shang2021discrete,shao2022pre,dong2024heterogeneity}, AGCRN\cite{bai2020adaptive}, GWNet\cite{wu2019graph}, and MTGNN\cite{wu2020connecting} introduce adaptive graph learning modules to discover underlying graph structures through end-to-end training. However, these graph structures remain fixed during inference, limiting their ability to capture time-varying spatial dependencies in traffic networks. To address this limitation, DGCRN\cite{li2023dynamic} and D2STGNN\cite{shao2022decoupled} further incorporate dynamic graph learning mechanisms.

In addition, graph-free methods have emerged as an alternative to STGNNs. Identity embedding-based methods alleviate spatial temporal indistinguishability by incorporating spatial and temporal identities\cite{shao2022spatial,liu2023spatio,zhou2026astpkeformer}, while STNorm\cite{deng2021st} employs spatial and temporal normalization to extract local spatial patterns and high-frequency temporal components, respectively. These methods achieve competitive forecasting performance without explicit graph modeling.

\subsection{Temporal Decomposition Method}
Beyond modeling spatial temporal dependencies, recent studies have explored the intrinsic temporal structure of time series through decomposition. Moving averages are commonly employed for time series decomposition\cite{yu2024rethinking}. For example, Autoformer\cite{wu2021autoformer} incorporates moving averages into the Transformer architecture to progressively separate trend-cyclical and seasonal components. Wavelet transforms provide another means of decomposing time series across different frequency scales\cite{murad2025wpmixer}. For instance, STWave\cite{fang2023spatio} employs discrete wavelet transforms to disentangle traffic signals into stable trends and fluctuating events. Taking into account the relationship between traffic patterns and their spatiotemporal context, STDN\cite{cao2025spatiotemporal} further incorporates spatiotemporal embeddings to extract trend components by element-wise multiplication with hidden node states, treating the remaining residuals as seasonal components. Another line of research explicitly exploits periodicity through periodic–residual decomposition. CycleNet\cite{lin2024cyclenet} learns recurring cycles and forecasts the remaining residuals. HyperD\cite{shao2026hyperd} captures daily and weekly periodic patterns through learnable embeddings and separately models residual fluctuations using a frequency-aware encoder.

However, the dependence of dynamic deviations on the underlying periodic structure remains underexplored. To this end, \texttt{DeFT} explicitly leverages cycle templates to guide the prediction of dynamic deviations.

\section{Methodology}

\paragraph{Problem Definition.}
Let \(\mathbf{x}_t\in\mathbb{R}^{N}\) denote the traffic measurements collected from \(N\) sensors at time step \(t\). Given the historical observations over the past \(L\) time steps \(\mathbf{X}=[\mathbf{x}_{t-L+1},\ldots,\mathbf{x}_t]^\top\in\mathbb{R}^{L\times N}\), traffic forecasting aims to predict the traffic measurements over the next \(H\) time steps \(\mathbf{Y}=[\mathbf{x}_{t+1},\ldots,\mathbf{x}_{t+H}]^\top\in\mathbb{R}^{H\times N}\).
In this work, we formulate traffic forecasting as a template-guided deviation forecasting problem. Let \(\mathbf{P}_{in}\in\mathbb{R}^{L\times N}\) and \(\mathbf{P}_{out}\in\mathbb{R}^{H\times N}\) denote the cycle template segments corresponding to the historical and forecasting windows, respectively. The historical deviations are defined as \(\mathbf{D}_{in}=\mathbf{X}-\mathbf{P}_{in}\). Our objective is to learn a mapping function \(f_\theta\) that predicts future deviations under the guidance of cycle templates:
\begin{equation}
    \widehat{\mathbf{D}}_{out}
=f_\theta(\mathbf{D}_{in},\mathbf{P}_{in},\mathbf{P}_{out}).
\end{equation}

The final traffic forecasts are obtained by:
\begin{equation}
\widehat{\mathbf{Y}}
=\mathbf{P}_{out}+\widehat{\mathbf{D}}_{out}.
\end{equation}

\begin{figure*}[!t]
    \centering
    \includegraphics[width=\linewidth]{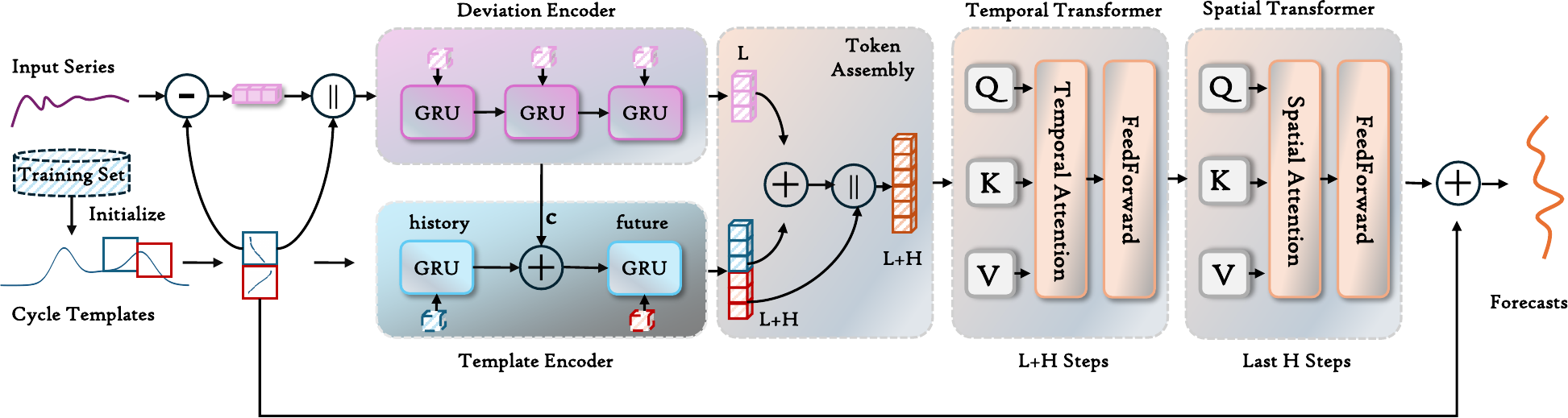}
    \caption{The Architecture of \texttt{DeFT}. (1) The Deviation Encoder jointly encodes historical deviations and their corresponding cycle template to characterize the current traffic state. (2) The Template Encoder processes the historical template, incorporates the traffic state at the forecast boundary, and then advances along the future template. (3) The historical states from both encoders are added at each step and concatenated with the future template states. The Temporal Transformer models dependencies across all \(L+H\) steps, and the Spatial Transformer models dependencies across sensors for the final \(H\) steps. The predicted deviations are added to the future template to obtain the traffic forecasts.}
    \label{fig:workflow}
\end{figure*}

\paragraph{Model Overview.}As illustrated in Figure \ref{fig:workflow}, \texttt{DeFT} forecasts traffic by learning dynamic deviations under the guidance of cycle templates. These templates serve both as a reference for characterizing historical deviations and as a guide for predicting their future evolution. We detail each component of \texttt{DeFT} in the following subsections.

\subsection{Cycle Template Construction}To capture recurring traffic patterns, we group complete daily sequences from the training set into \(K\) categories according to calendar information(e.g., weekdays and weekends). After smoothing each daily sequence, we compute the 10\% trimmed mean across days for each sensor and time slot, yielding fixed cycle templates \(\mathcal P\in\mathbb R^{K\times T\times N}\), where \(T\) denotes the number of time slots per day. Given the corresponding timestamps, we retrieve the historical and future templates, denoted by \(\mathbf P_{in}\in\mathbb R^{L\times N}\) and \(\mathbf P_{out}\in\mathbb R^{H\times N}\), respectively.

\subsection{Template-Guided Deviation Modeling}
\paragraph{Deviation Encoder.}
Given the historical observations \(\mathbf X\) and the corresponding cycle template \(\mathbf P_{in}\), we first compute the historical deviations as $\mathbf D_{in}=\mathbf X-\mathbf P_{in}.$
Since identical deviations may occur at different stages of the daily cycle, we jointly embed the historical deviations and their corresponding template values to preserve the periodic context:
\begin{equation}
    \mathbf E_d=\operatorname{FC}_d
(\mathbf D_{in}\parallel\mathbf P_{in}),
\end{equation}
where \(\mathbf E_d\in\mathbb R^{L\times N\times d}\), and \(\parallel\) denotes feature concatenation. To capture the temporal evolution of deviations, we employ a gated recurrent unit (GRU) with shared parameters across sensors. At each time step \(i\), the hidden state is updated as follows:
\begin{equation}
\begin{gathered}
\mathbf{R}^{i} = \sigma(\mathbf{E}_d^{i}\mathbf{W}_r
+ \mathbf{H}_d^{i-1}\mathbf{U}_r + \mathbf{b}_r), \\[3pt]
\mathbf{Z}^{i} = \sigma(\mathbf{E}_d^{i}\mathbf{W}_z
+ \mathbf{H}_d^{i-1}\mathbf{U}_z + \mathbf{b}_z), \\[3pt]
\widetilde{\mathbf{H}}_d^{i} =
\tanh(\mathbf{E}_d^{i}\mathbf{W}_h + \mathbf{b}_h
+ \mathbf{R}^{i} \odot
(\mathbf{H}_d^{i-1}\mathbf{U}_h + \mathbf{a}_h)), \\[3pt]
\mathbf{H}_d^{i} =
(1-\mathbf{Z}^{i}) \odot \widetilde{\mathbf{H}}_d^{i}
+ \mathbf{Z}^{i} \odot \mathbf{H}_d^{i-1}.
\end{gathered}
\label{eq:gru}
\end{equation}
where \(\mathbf R^i\) and \(\mathbf Z^i\) denote the reset and update gates, respectively. \(\sigma\) denotes the sigmoid function, and \(\odot\) denotes element-wise multiplication. The weight matrices and bias vectors are learnable parameters. The resulting hidden sequence \(\mathbf H_d\in\mathbb R^{L\times N\times 2d}\) is retained for subsequent token assembly. The final hidden state \(\mathbf c=\mathbf H_d^L\) summarizes the current deviation state and provides historical context for the template encoder.

\paragraph{Template Encoder.}
The cycle template provides prior information about the temporal evolution of traffic. To incorporate this information into deviation forecasting, we design a template encoder that processes the historical and future templates sequentially.

Specifically, the historical template is first projected into a high-dimensional space and encoded by a GRU:
\begin{equation}
   \mathbf H_p^{i}=\operatorname{GRU}_p
(\operatorname{FC}_p(\mathbf P_{in}^{i}),
\mathbf H_p^{i-1}), 
\end{equation}
where \(i=1,\ldots,L\). At the forecast boundary, we incorporate the current traffic state \(\mathbf c\) into the final historical template state:
\begin{equation}
    \widetilde{\mathbf H}_p^{L}
=\mathbf H_p^{L}+\mathbf c\mathbf W_c,
\end{equation}
where \(\mathbf W_c\) is a learnable projection matrix. The resulting hidden state initializes the subsequent recurrence over the future template:
\begin{equation}
    \widetilde{\mathbf H}_p^{L+j}
=\operatorname{GRU}_p
(\operatorname{FC}_p(\mathbf P_{out}^{j}),
\widetilde{\mathbf H}_p^{L+j-1}),
\end{equation}
where \(j=1,\ldots,H\). By conditioning the template recurrence on historical deviations, the encoder generates future representations that reflect both the current deviation state and the underlying periodic trajectory.

\paragraph{Token Assembly.}
To construct a unified representation of the historical and forecasting windows, we first project the historical deviation states and template states into a common feature space and fuse them through element-wise addition:
\begin{equation}
    \mathbf Z_{in}=\mathbf H_d\mathbf W_d+
\mathbf H_p\mathbf W_p,
\end{equation}
where \(\mathbf W_d,\mathbf W_p\in\mathbb R^{2d\times d}\) are learnable projection matrices. We then concatenate the fused historical representations and the projected future template representations along the temporal dimension:
\begin{equation}
\mathbf Z=\operatorname{Concat}_{time}
(\mathbf Z_{in},\widetilde{\mathbf H}_p\mathbf W_p)
+\mathbf E_{cal},
\end{equation}
where \(\mathbf E_{cal}\) encodes time-of-day and day-of-week information\cite{fang2023spatio}.
\subsection{Spatial Temporal Modeling}
The recurrent encoders capture the temporal evolution of deviations independently for each sensor. To further capture dependencies across time steps and sensors, we employ a temporal Transformer followed by a spatial Transformer.

\paragraph{Temporal Transformer.} Given the assembled tokens \(\mathbf Z\), we apply bidirectional self-attention along the temporal dimension, allowing each future representation to interact with historical deviations and the entire template trajectory. Specifically, the temporal Transformer is formulated as:
\begin{equation}
    \begin{gathered}
\widetilde{\mathbf Z}_t=\mathbf Z+
\operatorname{MSA}_t(\operatorname{LN}(\mathbf Z)),\\
\mathbf Z_t=\widetilde{\mathbf Z}_t+
\operatorname{FFN}_t(\operatorname{LN}(\widetilde{\mathbf Z}_t)),
\end{gathered}
\end{equation}
where \(\operatorname{MSA}_t(\cdot)\) denotes multi-head self-attention along the temporal dimension, defined as:
\begin{equation}
    \begin{gathered}
\operatorname{MSA}_t(\mathbf U)
=\operatorname{Concat}(\mathbf A_1,\ldots,\mathbf A_m)\mathbf W^O,\\[3pt]
\mathbf A_i=\operatorname{Softmax}
\left(\frac{\mathbf Q_i\mathbf K_i^\top}{\sqrt{d_h}}\right)\mathbf V_i,\\[3pt]
\mathbf Q_i=\mathbf U\mathbf W_i^Q,\quad
\mathbf K_i=\mathbf U\mathbf W_i^K,\quad
\mathbf V_i=\mathbf U\mathbf W_i^V.
\end{gathered}
\end{equation}

\paragraph{Spatial Transformer.}Traffic deviations at different sensors can exhibit spatial dependencies. We therefore retain the last \(H\) steps of \(\mathbf Z_t\) and apply self-attention across sensors:
\begin{equation}
    \begin{gathered}
\mathbf Z_f=\mathbf Z_t[L+1:L+H]+\mathbf E_s,\\
\widetilde{\mathbf Z}_s=\mathbf Z_f+
\operatorname{MSA}_s(\operatorname{LN}(\mathbf Z_f)),\\
\mathbf Z_s=\widetilde{\mathbf Z}_s+
\operatorname{FFN}_s(\operatorname{LN}(\widetilde{\mathbf Z}_s)),
\end{gathered}
\end{equation}
where \(\mathbf E_s\) denotes the spatial position embedding obtained through Node2Vec\cite{grover2016node2vec}. The spatial Transformer follows the same attention mechanism, with self-attention performed across the \(N\) sensors at each forecasting step.
\subsection{Output and Training}
 
Given the final representations \(\mathbf Z_s\), we employ a two-layer MLP to predict the future deviations:
\begin{equation}
    \widehat{\mathbf D}_{out}=
\operatorname{ReLU}(\mathbf Z_s\mathbf W_1+\mathbf b_1)
\mathbf W_2+\mathbf b_2,
\end{equation}
where \(\mathbf W_1\in\mathbb R^{d\times 2d}\) and \(\mathbf W_2\in\mathbb R^{2d\times 1}\) are learnable parameters. The final forecasts are obtained by adding the predicted deviations to the corresponding future templates:
\begin{equation}
    \widehat{\mathbf Y}=\mathbf P_{out}+\widehat{\mathbf D}_{out}.
\end{equation}
\texttt{DeFT} is trained by minimizing the mean absolute error (MAE):
\begin{equation}
    \mathcal L=\frac{1}{|\Omega|}
\sum_{(i,j)\in\Omega}
\left|\widehat{Y}_{i,j}-Y_{i,j}\right|,
\end{equation}
where \(\Omega\) denotes the set of observations across all forecasting steps and sensors.

\section{Experiments}

\subsection{Experiment Settings}
\paragraph{Datasets:} We evaluate \texttt{DeFT} on eight real-world traffic datasets. Six contain traffic flow measurements (PEMS03/04/07/08\cite{song2020spatial}, JiNan\cite{cao2025spatiotemporal}, and Seattle\cite{guo2023self,lv2026ripcn}), and two contain traffic speed measurements (PEMSD7(M) and PEMSD7(L)\cite{yu2017spatio}). The detailed statistics of each dataset are summarized in Table\ref{tab:datasets}.

\begin{table}[!t]
    \centering
    \small
    \setlength{\tabcolsep}{3pt}
    \renewcommand{\arraystretch}{1.12}
    \resizebox{\columnwidth}{!}{%
        \begin{tabular}{@{}cccccc@{}}
            \toprule
            \textbf{Dataset} & \textbf{Type} & \textbf{\#Sensors} &
            \textbf{\#Time steps} & \textbf{Interval (min)} & \textbf{Period} \\
            \midrule
            PEMS03    & Flow  &   358 & 26,208 &  5 & 2018/09--2018/11 \\
            PEMS04    & Flow  &   307 & 16,992 &  5 & 2018/01--2018/02 \\
            PEMS07    & Flow  &   883 & 28,224 &  5 & 2017/05--2017/08 \\
            PEMS08    & Flow  &   170 & 17,856 &  5 & 2016/07--2016/08 \\
            JiNan     & Flow  &   406 &  8,928 &  5 & 2016/08          \\
            Seattle   & Flow  &   323 &  8,760 & 60 & 2015/01--2015/12 \\
            PeMSD7(M) & Speed &   228 & 12,672 &  5 & 2012/05--2012/06 \\
            PeMSD7(L) & Speed & 1,026 & 12,672 &  5 & 2012/05--2012/06 \\
            \bottomrule
        \end{tabular}%
    }
    \caption{Statistics of datasets.}
    \label{tab:datasets}
\end{table}

\paragraph{Baselines:} We compare \texttt{DeFT} against 13 representative traffic forecasting models, grouped into four categories according to their modeling approaches. 1) STGNNs with predefined graphs: STGCN\cite{yu2017spatio} and DCRNN\cite{li2017diffusion}. 2) STGNNs with adaptive or dynamic graphs: AGCRN\cite{bai2020adaptive}, MTGNN\cite{wu2020connecting}, GWNet\cite{wu2019graph}, DGCRN\cite{li2023dynamic}, and D2STGNN\cite{shao2022decoupled}. 3) Graph-free methods: STID\cite{shao2022spatial} and STNorm\cite{deng2021st}. 4) Models based on temporal decomposition: includes CycleNet\cite{lin2024cyclenet}, STWave\cite{fang2023spatio}, STDN\cite{cao2025spatiotemporal}, and HyperD\cite{shao2026hyperd}.

\paragraph{Metrics:}We evaluate the forecasting accuracy of \texttt{DeFT} and all baseline models using three standard metrics for traffic forecasting, namely mean absolute error (MAE), root mean squared error (RMSE), and mean absolute percentage error (MAPE).

\paragraph{Implementation Details: } We implement \texttt{DeFT} on \texttt{BasicTS}\cite{shao2024exploring}, an open-source multivariate time series forecasting platform, and run all experiments on a single NVIDIA GeForce RTX 4090 GPU with 24 GB of memory. Across all datasets, we takes 12 historical observations as input and predicts the next 12 time steps. We use separate weekday and weekend templates for PEMS03, PEMS04, PEMS07, and PEMS08, and a single template for JiNan, Seattle, PeMSD7(M), and PeMSD7(L). The hidden dimension and dropout rate are set to 64 and 0.3, respectively. We train the model for 50 epochs with a batch size of 32, minimizing MAE with Adam\cite{kingma2014adam}. The initial learning rate is 0.002, with a weight decay of 0.0001. We halve the learning rate after epochs 1, 20, 25, and 35. The random seed is fixed at 2026 for all experiments.

\subsection{Main Results}

The experimental results are summarized in Tables \ref{tab:main-results} and \ref{tab:d7-results}. Overall, \texttt{DeFT} achieves state-of-the-art performance on the eight-dataset benchmark, ranking first in 18 of the 24 dataset–metric comparisons and second in five. These results demonstrate the effectiveness of our dynamic deviation forecasting framework.

STGCN and DCRNN model traffic dynamics using pre-defined graphs, whose ability to capture dependencies between sensors is limited by the accuracy of the assumed graph structure. To address this limitation, AGCRN, GWNet, and MTGNN incorporate adaptive graph learning modules that infer spatial dependencies directly from traffic data during end-to-end training. DGCRN and D2STGNN further improve forecasting accuracy by modeling time-varying spatial dependencies with dynamic graphs. In particular, D2STGNN explicitly decouples traffic signals into diffusion and inherent components and models them separately, contributing to its strong forecasting performance. Given the spatial temporal indistinguishability of traffic patterns, methods such as STID and STNorm are also effective for traffic forecasting without relying on graph convolutions. Methods based on temporal decomposition, such as STWave and HyperD, generally outperform the STGNN baselines. STWave applies a wavelet transform to separate traffic signals into trend and event, and models each component separately. HyperD extracts daily and weekly patterns from the data and models the periodic and residual components separately. These results suggest that explicitly modeling distinct temporal patterns improves forecasting accuracy. \texttt{DeFT}, however, learns to forecast dynamic deviations under the guidance of periodic templates, enabling accurate predictions. Taken together, the results demonstrate the superiority of our approach in traffic forecasting.
\ifdefined\section
  \let\TrafficResultsStart\relax
  \let\TrafficResultsFinish\relax
\else
  \documentclass[twocolumn]{article}
  \usepackage[margin=.75in]{geometry}
  \usepackage{booktabs,multirow,graphicx,xcolor}
  \def\TrafficResultsStart{\begin{document}}
  \def\TrafficResultsFinish{\end{document}}
\fi
\TrafficResultsStart
\begin{table*}[t]
\centering
\small
\setlength{\tabcolsep}{2.5pt}
\renewcommand{\arraystretch}{1.13}
\definecolor{TrafficTableGray}{HTML}{E6E6E6}
\setlength{\aboverulesep}{0pt}
\setlength{\belowrulesep}{0pt}
\newcommand{\TrafficShade}[1]{%
  \begingroup
  \setlength{\fboxsep}{0pt}%
  \hspace*{-\tabcolsep}%
  \colorbox{TrafficTableGray}{%
    \rule[-0.34\baselineskip]{0pt}{1.13\baselineskip}%
    \hspace{\tabcolsep}\makebox[3.7em][c]{\textbf{#1}}\hspace{\tabcolsep}}%
  \hspace*{-\tabcolsep}%
  \endgroup}
\resizebox{\textwidth}{!}{%
\begin{tabular}{c|c|cc|ccccc|cc|cccc|c}
\toprule
\textbf{Datasets} & Metric & STGCN & DCRNN & AGCRN & MTGNN & GWNet & DGCRN & D2STGNN & STID & STNorm & CycleNet & STWave & STDN & HyperD & DeFT \\
\midrule
\multirow{3}{*}{\textbf{PEMS03}} & MAE & 15.83 & 15.54 & 15.24 & 14.87 & \underline{14.62} & 14.66 & 14.63 & 15.33 & 15.32 & 17.45 & 14.93 & 16.05 & 14.83 & \TrafficShade{14.50} \\
 & RMSE & 27.51 & 27.18 & 26.65 & 25.62 & 25.59 & 26.39 & 26.31 & 27.40 & 25.93 & 27.35 & 26.79 & 27.51 & \TrafficShade{23.87} & \underline{25.37} \\
 & MAPE & 16.13\% & 15.62\% & 15.89\% & 15.29\% & 15.52\% & 15.23\% & 15.32\% & 16.40\% & \TrafficShade{14.37\%} & 19.97\% & 15.28\% & 17.71\% & 16.32\% & \underline{15.10\%} \\
\hline
\multirow{3}{*}{\textbf{PEMS04}} & MAE & 19.76 & 19.66 & 19.28 & 19.13 & 18.80 & 18.84 & 18.42 & 18.35 & 19.21 & 23.16 & \underline{18.25} & 18.67 & 18.31 & \TrafficShade{18.05} \\
 & RMSE & 31.51 & 31.18 & 31.02 & 31.03 & 30.14 & 30.48 & 29.97 & \underline{29.86} & 32.30 & 35.86 & 30.03 & 30.92 & 30.17 & \TrafficShade{29.75} \\
 & MAPE & 13.48\% & 13.45\% & 13.18\% & 13.22\% & 13.19\% & 12.92\% & 12.81\% & 12.50\% & 13.05\% & 17.02\% & \underline{12.37\%} & 13.16 & 12.59\% & \TrafficShade{12.24\%} \\
\hline
\multirow{3}{*}{P\textbf{EMS07}} & MAE & 22.25 & 21.16 & 20.68 & 21.01 & 20.44 & 20.04 & 19.49 & 19.61 & 20.59 & 24.78 & \underline{19.41} & 21.35 & 19.47 & \TrafficShade{18.89} \\
 & RMSE & 35.83 & 34.15 & 34.45 & 34.14 & 33.38 & 32.86 & \underline{32.59} & 32.69 & 34.86 & 38.91 & 33.22 & 35.92 & 33.34 & \TrafficShade{32.20} \\
 & MAPE & 9.47\% & 9.02\% & 8.77\% & 8.92\% & 8.71\% & 8.63\% & 8.09\% & 8.31\% & 8.61\% & 11.15\% & \underline{8.08\%} & 10.05\% & 8.12\% & \TrafficShade{7.80\%} \\
\hline
\multirow{3}{*}{\textbf{PEMS08}} & MAE & 16.19 & 15.23 & 15.78 & 15.25 & 14.67 & 14.77 & 14.10 & 14.21 & 15.39 & 18.72 & 13.83 & 14.55 & \underline{13.58} & \TrafficShade{13.31} \\
 & RMSE & 25.51 & 24.17 & 24.76 & 24.22 & 23.55 & 23.81 & 23.36 & 23.35 & 24.80 & 29.02 & 23.41 & 24.06 & \underline{23.34} & \TrafficShade{23.02} \\
 & MAPE & 10.82\% & 10.21\% & 10.42\% & 10.66\% & 9.46\% & 9.77\% & 9.33\% & 9.32\% & 9.91\% & 12.28\% & 9.51\% & 10.05\% & \underline{9.00\%} & \TrafficShade{8.83\%} \\
\hline
\multirow{3}{*}{\textbf{JiNan}} & MAE & 9.14 & 9.09 & 9.19 & 8.81 & 8.72 & 8.55 & \underline{8.46} & 8.52 & 8.88 & 9.12 & 8.70 & 8.65 & 8.53 & \TrafficShade{8.12} \\
 & RMSE & 15.66 & 15.81 & 15.92 & 15.17 & 15.06 & 14.73 & \underline{14.56} & 14.64 & 15.32 & 15.45 & 15.10 & 14.85 & 14.61 & \TrafficShade{14.15} \\
 & MAPE & 37.38\% & 36.58\% & 39.43\% & 37.67\% & 34.66\% & 35.22\% & 33.83\% & 35.77\% & 36.32\% & 40.65\% & 37.51\% & \underline{33.31\%} & 36.10\% & \TrafficShade{33.29\%} \\
\hline
\multirow{3}{*}{\textbf{Seattle}} & MAE & 101.49 & 91.41 & 84.47 & 87.37 & 82.64 & 85.79 & 79.30 & 81.29 & 83.91 & 118.90 & \underline{78.67} & 79.18 & 86.96 & \TrafficShade{72.76} \\
 & RMSE & 159.66 & 153.06 & 137.40 & 139.82 & \underline{134.72} & 147.49 & 137.57 & 142.40 & 135.06 & 190.37 & 136.25 & 140.42 & 147.35 & \TrafficShade{119.69} \\
 & MAPE & 58.07\% & 56.40\% & 35.70\% & 50.06\% & 31.45\% & 44.70\% & \TrafficShade{27.88\%} & 44.40\% & 31.68\% & 112.43\% & \underline{30.17\%} & 34.63\% & 72.20\% & 34.30\% \\
\bottomrule
\end{tabular}%
}
\par
\caption[Traffic forecasting performance on six datasets]{Traffic forecasting performance on flow datasets.
  The best results are \colorbox{TrafficTableGray}{\textbf{bolded}} with gray shading,
  and the second-best results are \underline{underlined}.}
\label{tab:main-results}
\end{table*}
\TrafficResultsFinish

\ifdefined\section
  \def\DSevenStart{\begin{table}[t]\centering}
  \let\DSevenCaption\caption
  \def\DSevenEnd{\end{table}}
\else
  \documentclass[border=4pt]{standalone}
  \usepackage{booktabs,multirow,graphicx,xcolor,capt-of,newtxtext}
  \def\DSevenStart{\begin{document}\begin{minipage}{3.25in}\centering}
  \def\DSevenCaption{\captionof{table}}
  \def\DSevenEnd{\end{minipage}\end{document}}
\fi

\DSevenStart
\small
\setlength{\tabcolsep}{2pt}
\setlength{\aboverulesep}{0pt}
\setlength{\belowrulesep}{0pt}
\renewcommand{\arraystretch}{1}
\definecolor{DSevenGray}{HTML}{E6E6E6}
\newlength{\DSevenMetricWidth}
\settowidth{\DSevenMetricWidth}{\textbf{MAPE}}
\newcommand{\DSevenMetric}[1]{%
  \makebox[\DSevenMetricWidth][c]{\textbf{#1}}}
\newcommand{\DSevenBest}[1]{%
  \makebox[\DSevenMetricWidth][c]{%
    \begingroup
    \setlength{\fboxsep}{0pt}%
    \colorbox{DSevenGray}{\strut\hspace{\tabcolsep}\DSevenMetric{#1}\hspace{\tabcolsep}}%
    \endgroup}}
\newsavebox{\DSevenTableBox}
\sbox{\DSevenTableBox}{%
\begin{tabular}{c|ccc|ccc}
\toprule
\multirow{2}{*}{Model}
  & \multicolumn{3}{c|}{\textbf{D7(M)}}
  & \multicolumn{3}{c}{\textbf{D7(L)}} \\
\cline{2-7}
  & \DSevenMetric{MAE} & \DSevenMetric{RMSE} & \DSevenMetric{MAPE}
  & \DSevenMetric{MAE} & \DSevenMetric{RMSE} & \DSevenMetric{MAPE} \\
\midrule
STGCN   & 2.72 & 5.41 & 6.88\% & 2.98 & 5.93 & 7.65\% \\
DCRNN   & 2.85 & 5.82 & 7.11\% & 3.14 & 6.38 & 7.83\% \\
\hline
AGCRN   & 2.67 & 5.36 & 6.71\% & 2.86 & 5.80 & 7.27\% \\
MTGNN   & 2.62 & 5.31 & 6.68\% & 2.89 & 5.90 & 7.19\% \\
GWNet   & 2.63 & 5.36 & 6.65\% & 2.84 & 5.71 & 7.24\% \\
DGCRN   & 2.70 & 5.55 & 6.76\% & 2.85 & 5.75 & 7.28\% \\
D2STGNN & \underline{2.56} & 5.30 & \underline{6.48\%}
        & \DSevenBest{2.69} & \DSevenBest{5.46} & \DSevenBest{6.71\%} \\
\hline
STID    & \underline{2.56} & \underline{5.27} & 6.52\% & 2.79 & 5.76 & 7.12\% \\
ST-Norm & 2.62 & 5.34 & 6.57\% & 2.85 & 5.83 & 7.09\% \\
\hline
CycleNet & 3.05 & 6.09 & 7.78\% & 3.23 & 6.46 & 8.27\% \\
STWave   & 2.60 & 5.31 & 6.62\% & 2.88 & 5.92 & 7.23\% \\
STDN     & 2.65 & 5.47 & 6.75\% & 2.94 & 6.02 & 7.46\% \\
HyperD   & 2.76 & 5.38 & 7.08\% & 2.95 & 5.82 & 7.53\% \\
\hline
\textbf{DeFT} & \DSevenBest{2.54} & \DSevenBest{5.20} & \DSevenBest{6.45\%}
              & \underline{2.77} & \underline{5.65} & \underline{7.07\%} \\
\bottomrule
\end{tabular}%
}
\ifdim\wd\DSevenTableBox>\linewidth
  \resizebox{\linewidth}{!}{\usebox{\DSevenTableBox}}%
\else
  \usebox{\DSevenTableBox}%
\fi
\par
\DSevenCaption[Traffic forecasting performance on D7(M) and D7(L)]{%
  Traffic forecasting performance on speed datasets.
  The best results are \colorbox{DSevenGray}{\textbf{bolded}} with gray shading,
  and the \mbox{second-best} results are \underline{underlined}.}
\label{tab:d7-results}
\DSevenEnd

\subsection{Ablation Study}
To further evaluate the effectiveness of the \texttt{DeFT} architecture, we design two ablation variants to examine the contributions of deviation forecasting and template guidance:
\begin{itemize}
    \item \textbf{w/o Dev-F} removes deviation forecasting. The model directly predicts future traffic values without adding the corresponding template values.
    \item \textbf{w/o Temp-G} removes template guidance and models only the residual sequence. The template GRU is removed, and the Transformer receives only the hidden states from the deviation encoder.
\end{itemize}
We also develop four ablation variants to assess the contribution of each architectural component.
\begin{itemize}
    \item \textbf{w/o Template GRU} removes the template GRU and feeds the template sequence directly into the Transformer.
    \item \textbf{w/o T-Trans} removes the temporal Transformer, eliminating self-attention across time steps in the deviation representations.
    \item \textbf{w/o S-Trans} removes the spatial Transformer, eliminating self-attention across sensors in the deviation representations.
    \item \textbf{w/o ST-Trans} removes both Transformers and predicts future deviations directly from the hidden states of the template GRU.
\end{itemize}
We conduct ablation experiments on PEMS03, PEMS04, PEMS07, and PEMS08. Table \ref{tab:ablation} presents the results, and our main findings are summarized below.
\paragraph{The advance of architecture.} Among the architectural variants, \textbf{w/o Dev-F} shows the largest drop in performance, supporting the choice to forecast deviations. We attribute this decline to the greater difficulty of predicting the full traffic signal directly. With the periodic pattern already captured by the template, even a relatively simple model can focus on learning the remaining deviations. \textbf{w/o Temp-G} also leads to a noticeable decline, highlighting the value of template guidance. We hypothesize that the template provides a reference for how traffic typically evolves over the forecast horizon, helping the model anticipate how the observed deviations will develop. These findings highlight the advantage of template-guided deviation forecasting for both traffic prediction.
\paragraph{The effectiveness of components.} Overall, each component contributes to forecasting performance, although its contribution varies across datasets. On PEMS03, removing the temporal Transformer causes a larger performance drop than removing the spatial Transformer, whereas the opposite holds on PEMS04. This difference may reflect variation in the relative strength of temporal and spatial dependencies across datasets.

\ifdefined\section
  \def\AblationStart{\begin{table*}[t]\centering}
  \let\AblationCaption\caption
  \def\AblationEnd{\end{table*}}
\else
  \documentclass[border=4pt]{standalone}
  \usepackage{graphicx,multirow,booktabs,capt-of}
  \usepackage{newtxtext}
  \def\AblationStart{\begin{document}\begin{minipage}{7in}\centering}
  \def\AblationCaption{\captionof{table}}
  \def\AblationEnd{\end{minipage}\end{document}}
\fi
\AblationStart
\setlength{\tabcolsep}{4pt}
\setlength{\aboverulesep}{0pt}
\setlength{\belowrulesep}{0pt}
\renewcommand{\arraystretch}{1.2}
\newlength{\AblationMetricWidth}
\settowidth{\AblationMetricWidth}{MAPE (\%)}
\newcommand{\AblationMetricHeader}[1]{\makebox[\AblationMetricWidth][c]{#1}}
\resizebox{\linewidth}{!}{%
\begin{tabular}{c|ccc|ccc|ccc|ccc}
\toprule
\multirow{2}{*}{\textbf{Variants}}
  & \multicolumn{3}{c|}{\textbf{PEMS03}} & \multicolumn{3}{c|}{\textbf{PEMS04}}
  & \multicolumn{3}{c|}{\textbf{PEMS07}} & \multicolumn{3}{c}{\textbf{PEMS08}} \\
\cline{2-13}
  & \AblationMetricHeader{MAE} & \AblationMetricHeader{RMSE} & \AblationMetricHeader{MAPE (\%)}
  & \AblationMetricHeader{MAE} & \AblationMetricHeader{RMSE} & \AblationMetricHeader{MAPE (\%)}
  & \AblationMetricHeader{MAE} & \AblationMetricHeader{RMSE} & \AblationMetricHeader{MAPE (\%)}
  & \AblationMetricHeader{MAE} & \AblationMetricHeader{RMSE} & \AblationMetricHeader{MAPE (\%)} \\
\midrule
w/o Dev-F        & 14.65 & 25.66 & 15.53 & 18.37 & 30.03 & 12.67 & 19.65 & 32.91 & 8.15 & 13.70 & 23.21 & 8.91 \\
w/o Tem-G        & 15.08 & 26.55 & 15.89 & 18.32 & 30.04 & 12.83 & 19.57 & 32.81 & 8.26 & 13.62 & 23.26 & 8.90 \\
\midrule
w/o Template GRU & 14.67 & 25.63 & 15.79 & 18.08 & 29.77 & 12.30 & 18.95 & 32.25 & 7.84 & 13.35 & 23.04 & 8.90 \\
w/o T-Trans      & 14.96 & 26.16 & 15.70 & 18.07 & 29.79 & 12.29 & 19.01 & 32.32 & 7.84 & 13.43 & 23.23 & 8.90 \\
w/o S-Trans      & 14.78 & 25.92 & 15.48 & 18.36 & 30.11 & 12.39 & 19.08 & 32.51 & 7.86 & 13.48 & 23.18 & 8.86 \\
w/o ST-Trans     & 14.89 & 26.49 & 15.62 & 18.43 & 30.18 & 12.42 & 19.32 & 32.69 & 7.98 & 13.66 & 23.35 & 8.91 \\
\hline
DeFT & \textbf{14.51} & \textbf{25.37} & \textbf{15.11}
     & \textbf{18.05} & \textbf{29.75} & \textbf{12.24}
     & \textbf{18.89} & \textbf{32.20} & \textbf{7.80}
     & \textbf{13.31} & \textbf{23.02} & \textbf{8.83} \\
\bottomrule
\end{tabular}%
}
\par
\AblationCaption{Ablation results of DeFT on four traffic datasets.
  \textbf{Bold} values indicate the best results.}
\label{tab:ablation}
\AblationEnd

\subsection{Efficiency}
\begin{figure}[!t]
    \centering
    \includegraphics[width=\linewidth]{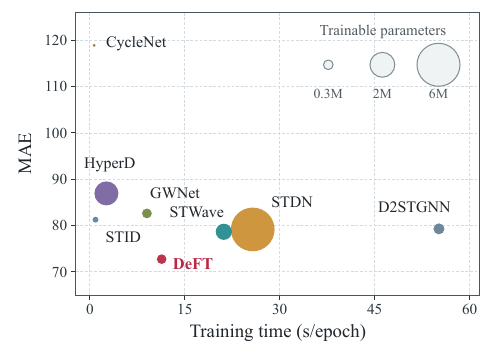}
    \caption{Efficiency comparison on Seattle.}
    \label{fig:efficiency}
\end{figure}

Figure \ref{fig:efficiency} compares the models on Seattle under the same experimental settings in terms of parameter count, training time per epoch, and forecasting accuracy. CycleNet is lightweight but yields the highest MAE. STWave outperforms most baselines but requires more parameters and takes longer to train per epoch. HyperD trains efficiently and achieves competitive accuracy, although it has substantially more parameters. Overall, \texttt{DeFT} achieves the lowest MAE while maintaining a favorable balance between model size and training efficiency.

\subsection{Parameter Sensitivity}

\begin{figure}[!t]
    \centering
    \includegraphics[width=\linewidth]{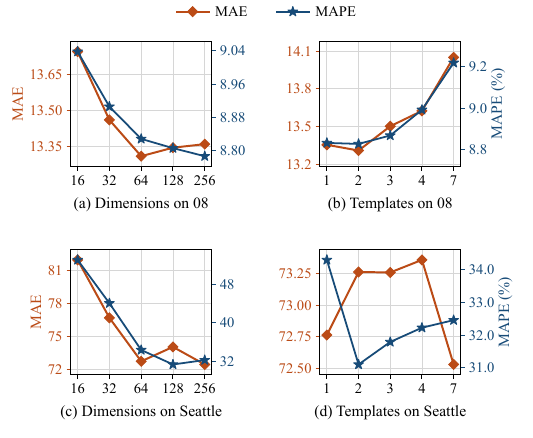}
    \caption{Parameter Sensitivity.}
    \label{fig:sensitivity}
\end{figure}

We examine the sensitivity of \texttt{DeFT} to two hyperparameters on PEMS08 and Seattle: the model dimension \(d\) and the number of templates \(K\). For the width experiment, we vary dimension over \(\{16, 32, 64, 128, 256\}\), fixing \(K=2\) on PEMS08 and \(K=1\) on Seattle. For the template experiment, we fix \(d=64\) and vary \(K\) over \(\{1, 2, 3, 4, 7\}\), ranging from a single template shared across all days to a separate template for each day of the week. As shown in Figure \ref{fig:sensitivity}, forecasting errors are substantially higher at \(d=16\), suggesting that the smallest model may underfit. Increasing \(d\) to 64 improves accuracy on both datasets, while further increases yield diminishing returns. These results suggest that moderate model capacity is sufficient for deviation forecasting. The effect of template granularity varies across datasets. Separate weekday and weekend templates (\(K=2\)) perform best on PEMS08, whereas Seattle is less sensitive to template granularity. We attribute this contrast to the finer sampling resolution of PEMS08 relative to Seattle.

\begin{figure}[!t]
    \centering
    \includegraphics[width=\columnwidth]{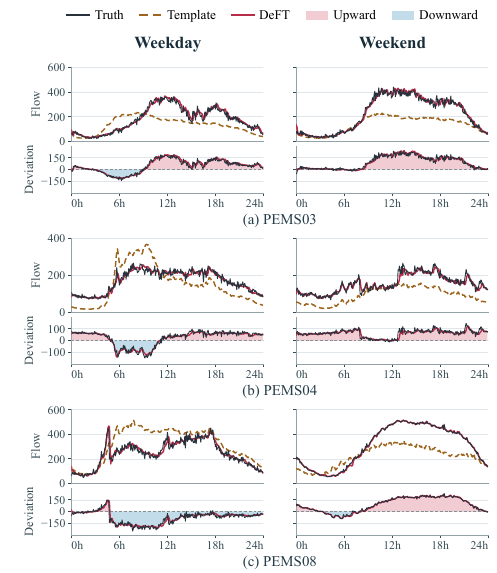}
    \caption{Dynamic deviation forecasting by \texttt{DeFT} on weekday and weekend. The upper panels show traffic flow, and the lower panels show deviations from the corresponding templates. Pink (Upward) and blue (Downward) indicate forecasts above and below the template, respectively.}
    \label{fig:dev_vis}
\end{figure}

\begin{figure}[!t]
    \centering
    \includegraphics[width=\linewidth]{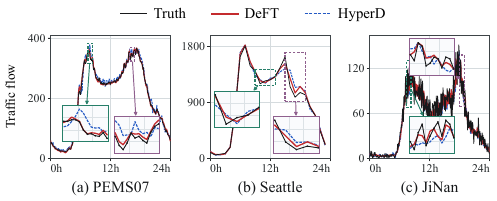}
    \caption{Prediction Visualization.}
    \label{fig:pred_vis}
\end{figure}

\subsection{Case Study}

\paragraph{Deviation forecasting visualization.} Figure~\ref{fig:dev_vis} illustrates the ability of \texttt{DeFT} to capture deviations associated with temporal shifts and amplitude variations. On the weekday, \texttt{DeFT} tracks the morning peak that occurs earlier than the template peak. On the weekend, it captures the substantially higher traffic flow despite a similar overall temporal pattern.

\paragraph{Prediction visualization.} Figure~\ref{fig:pred_vis} compares \texttt{DeFT} with HyperD, which models periodic and residual components separately. Both models capture the overall daily traffic patterns. However, the enlarged views reveal that our model more accurately captures traffic dynamics. These results highlight the advantage of template-guided deviation forecasting in capturing dynamic traffic variations.

\section{Conclusion and Future work}
In this paper, we propose Deviation Forecasting with Template Guidance, a framework that forecasts traffic by learning dynamic deviations from fixed cycle templates. Unlike existing decomposition-based methods that model periodic and residual components separately, \texttt{DeFT} exploits the relationship between periodic patterns and dynamic deviations by incorporating both historical deviations and future template trajectories into deviation forecasting. Extensive experiments on eight real-world traffic datasets demonstrate the superior performance in traffic forecasting.

Nevertheless, \texttt{DeFT} relies on predefined calendar categories for template construction, which may overlook the heterogeneity of traffic patterns within the same category. Future work will explore data-driven template learning and adaptive template selection to better accommodate diverse traffic patterns.

\section*{Acknowledgments}
This research received partial funding from the National Natural Science Foundation of China under Grant No. 52402453, 62003267, and 62606427. The authors also acknowledge support from the National Key Laboratory of Air-based Information Perception and Fusion (Grant No. 202471) and the Innovation Foundation for Doctor Dissertation of Northwestern Polytechnical University, China (Grant No. CX2026047).

\bibliographystyle{named}
\bibliography{ijcai27}

\end{document}